\documentclass[runningheads]{llncs}

\usepackage[T1]{fontenc}
\usepackage{amsfonts, amsmath, amssymb}
\usepackage{mathtools}
\usepackage{graphicx}
\usepackage[hidelinks]{hyperref}
\usepackage{comment}
\usepackage[dvipsnames]{xcolor}
\usepackage{subcaption}
\usepackage{wrapfig}
\usepackage{tikz}
\usetikzlibrary{
    backgrounds,
    arrows.meta,
    calc,
    intersections,
    shapes,
    cd,
    decorations.pathreplacing,
    decorations.markings,
    math,
    positioning
}
\tikzset{
  >={Stealth},
  every path/.style={line cap=round},
}
\usepackage{pgfplots}
\pgfplotsset{compat=1.18}
\usepgfplotslibrary{statistics}

\newcommand{\cA}{\mathcal{A}}
\newcommand{\cB}{\mathcal{B}}
\newcommand{\cC}{\mathcal{C}}
\newcommand{\cE}{\mathcal{E}}
\newcommand{\cG}{\mathcal{G}}
\newcommand{\cU}{\mathcal{U}}
\newcommand{\cL}{\mathcal{L}}
\newcommand{\cW}{\mathcal{W}}
\newcommand{\R}{\mathbb{R}}

\DeclareMathOperator{\ad}{ad}
\DeclareMathOperator{\SO}{SO}
\DeclareMathOperator{\SE}{SE}

\DeclareMathOperator{\SIM}{SIM}
\DeclareMathOperator{\Aff}{Aff}
\DeclareMathOperator{\sima}{\mathfrak{sim}}
\DeclareMathOperator{\TV}{TV}
\DeclareMathOperator{\PC}{PC}
\DeclareMathOperator{\tr}{tr}

\newcommand*{\diff}{\mathrm{d}}
\DeclareMathOperator{\divergence}{div}

\newif\ifcameraready
\camerareadytrue

\begin{document}
\title{Multi-Scale Roto-Translational Total Variation}
\ifcameraready
\author{
\mbox{
Remco Duits\inst{1} \&
Finn M. Sherry\inst{1} \and 
Leanne Vis\inst{1} \and
Luis A. Zavala Mondrag{\'o}n\inst{2}
}}
\authorrunning{R. Duits \& F.M. Sherry, L. Vis,
and L.A. Zavala Mondrag{\'o}n}
\institute{CASA \& EAISI, Dept. of Mathematics \& Computer Science, Eindhoven University of Technology, the Netherlands \\ \email{\{r.duits, f.m.sherryl, l.vis\}@tue.nl}
\and
Video-Coding \& Architectures Group, Dept. of Electrical Engineering, Eindhoven University of Technology, the Netherlands \\ \email{l.a.zavala.mondragon@tue.nl} }
\fi

\maketitle 

\begin{abstract}
We introduce multi-scale roto-translational total variation (MS-RT-TV) flow, a translation, rotation, and scaling equivariant multi-scale crossing-preserving flow on images via total variation flows on continuous wavelet transform (CWT) coefficients. 
We prove \(\SIM(2)\)-equivariance of the effective operators in the image domain,
and we show how the flows move locally along specific geodesics that can be approximated with specific exponential curves in \(\SIM(2)\).
For this we prove an approximation theorem, and show that for reasonable settings of the left-invariant metric parameters the approximations are good.

We include experimental denoising experiments.
Our proposed MS-RT-TV achieves higher PSNR than roto-translational total variation (RT-TV) flow, which uses total variation flows on \(\SE(2)\),
revealing the performance benefit of the multi-scale decomposition in \(\SIM(2)\).
MS-RT-TV also attains higher PSNR than non-PDE based methods, such as soft-thresholding of CWT coefficients and BM3D.
\end{abstract}

\section{Introduction}
Total variation (TV) flow is a popular PDE-based processing technique for denoising images while preserving sharp edges.
The TV flow PDE is found by taking the \(\mathbb{L}_2\) gradient flow of the TV functional, which is the integral of the norm of the gradient.
Intuitively, this gradient flow reduces the TV as much as possible without changing (in an \(\mathbb{L}_2\) sense) the image too much.
TV flow was initially applied to images modeled as functions on \(\R^2\) \cite{Rudin1992NonlinearAlgorithms} with advanced computational schemes \cite{Chambolle2011AFP}.
In 2019 \cite{Chambolle2019TotalVariation,Duits2019TotalOrientations}, TV was extended to roto-translational total variation (RT-TV) on the Lie group of roto-translations \(\SE(2)\), which better deals with corners, occlusions, crossing lines/edges than standard \(\R^2\) TV when denoising images \cite{Smets2021TotalOrientations}.
For a review on various effective TV methods on position-and-orientation space, with many viewpoints and extensions see \cite{Pragliola2023BeyondVariance}.

We now further extend TV flow to the similarity group \(\SIM(2)\) in order to obtain \emph{multi-scale} roto-translational total variation (MS-RT-TV) flow. 

Multi-scale crossing-preserving regularisers on \(\SIM(2)\) were proposed \cite{Sharma2015LeftGroup} a decade ago, extending coherence-enhancing diffusions \cite{Fran2009,Weickert1999CoherenceFiltering} to the multi-scale setting.
Despite visually appealing enhancements of multi-scale line structures \cite{Sharma2015LeftGroup} they performed weakly in terms of PSNR \cite{Sharma2015LeftGroup} and the \(\SIM(2)\)-PDEs were never really pursued.
However, diffusion methods disrupt image plateaus;
this was to a large extent remedied by combining advanced diffusion-shock filtering \cite{Sherry2026DiffusionSpace,Schaefer2024RegularisedInpainting} on \(\SE(2)\) with cake-wavelets \cite{Sherry2025OrientationCake} to improve PSNR. Alternatively, our TV PDE-flow approach on \(\SIM(2)\)overcomes much of the short-comings of \cite{Sharma2015LeftGroup} and still produces qualitative good propagation of crossing multi-scale line structures.  
\vspace{-0.5cm}

\subsubsection{Contributions.}
In this article, we extend RT-TV flow on \(\SE(2)\), which already deals well with plateaus and crossings, to MS-RT-TV flow on \(\SIM(2)\), which can better handle structures (occluding plateaus, crossing lines) at varying scales.
The main contributions are as follows:
\begin{itemize}
\item \textbf{Methodological:} Instead of lifting with multi-scale cakewavelets \cite{Sharma2015LeftGroup}, we perform the CWT with the Simoncelli pyramid \cite{Simoncelli1995SteerableComputation}, avoiding isotropic regularisation which harms PSNR performance in denoising. 
We additionally perform TV flow instead of diffusion on the CWT. By Lem.~\ref{lem:metric_tools}, it uses the true divergence and allows for scale-coupling in contrast to \cite{Sharma2015LeftGroup}.
\item \textbf{Theoretical:} In Thm.~\ref{thm:tv_flow_equivariance} we prove MS-RT-TV is equivariant to translations, rotations, and scalings.
We also give a geometric interpretation of the geodesics along which the TV flow acts. 
In Thm.~\ref{thm:exponential_approximation} we prove that these geodesics can be closely approximated by exponential curves.
This result is widely applicable, e.g. it improves estimates justifying PDE-G-CNNs \cite{Bellaard2023AnalysisPDEGCNNs}.
\item \textbf{Experimental:} We compare MS-RT-TV to RT-TV \cite{Chambolle2019TotalVariation,Smets2021TotalOrientations}, soft thresholding of wavelet coefficients \cite{Donoho1995DenoisingThresholding}, and BM3D \cite{Dabov2007ImageFiltering} on denoising a medical image corrupted by correlated noise.
We see that MS-RT-TV outperforms our baselines in terms of PSNR.
Qualitatively, MS-RT-TV better preserves line crossings at multiple scales than RT-TV.
\end{itemize}

\section{Preliminaries}

\subsubsection{Similarity group.}
The similarity group \(\SIM(2) = \R^2 \rtimes (\SO(2) \times \R_+)\) is the group of similarity transformations on the Euclidean plane, i.e.\ the Lie group of all translations, rotations, and isotropic scalings. 
The group product is given by \(g_1 g_2 = (\vec{x}_1, R_1, a_1) (\vec{x}_2, R_2, a_2) \coloneqq (\vec{x}_1 + a_1 R_1 \vec{x}_2, R_1 R_2, a_1 a_2)\), with \(\vec{x}_i, R_i, a_i\) the translation, rotation, and scaling parts, and the action on \(\R^2\) is given by
\begin{equation}\label{eq:action}
(\vec{x}, R, a) \vec{y} = \vec{x} + a R \vec{y}.
\end{equation}
One has \((g_1 g_2) \vec{y} = g_1 (g_2 \vec{y})\). 
The unit element is  \(e \coloneqq (\vec{0}, I, 1)\).
Since \(\R^2 \rtimes (\SO(2) \times \R_+) \cong \R^2 \times S^1 \times \R_+\), we 
parametrise \(\SIM(2)\) by \(((x, y), R, a) \leftrightarrow (x, y, \theta, a) \in \R^2 \times [-\pi, \pi) \times \R_+\), with \(\theta\) the counter-clockwise rotation angle of \(R\).
The left Haar measure 
is given by \(\diff g = a^{-3} \diff x \diff y \diff \theta \diff a\).

For the Lie algebra \(\sima(2) \cong T_e \SIM(2)\) we choose the following basis: 
\(A_1 \coloneqq \partial_x|_e, A_2 \coloneqq \partial_y|_e, A_3 \coloneqq \partial_\theta|_e, A_4 \coloneqq \partial_a|_e\). This basis can be pushed forward to a global left-invariant frame on \(\SIM(2)\) using the left action, i.e.\ \(\cA_i|_g \coloneqq (L_g)_* A_i\), with \(L_g h = g h\). Expressing this in the static frame of our parametrisation, for each \(g = (x, y, a, \theta)\) identifying 
\(\left.\partial_x\right|_g = \partial_x\) in that static frame, we find that
\begin{equation}\label{eq:left-invariant_frame}
\begin{aligned}
\cA_1|_g & = a \cos(\theta) \partial_x + a \sin(\theta) \partial_y, \ \cA_2|_g = -a \sin(\theta) \partial_x + a \cos(\theta) \partial_y, \\
\cA_3|_g & = \partial_\theta, \textrm{ and} \
\cA_4|_g = a \partial_a. 
\end{aligned}
\end{equation}
\subsubsection{Metric.}
We consider left-invariant metric tensor fields (`metrics' for short). One can show that these are precisely the metrics \(\cG\) such that \(\cG(X, Y)\) is constant for all left-invariant vector fields \(X, Y\). We define the components of the metric w.r.t.\ the left-invariant frame \eqref{eq:left-invariant_frame} as \(g_{ij} \coloneqq \cG(\cA_i, \cA_j)\). We consider in particular metrics that are diagonal in this frame, so that \(g_{ij} = w_i^2 \delta_{ij}\) for some \(w_i > 0\).
Such metrics have a straight-forward interpretation: \(w_1\), \(w_2\), \(w_3\), and \(w_4\) define the cost of moving forwards, moving sideways, turning, and zooming, respectively.

The metric defines various operators:
Let \(f\) and \(X \coloneqq \sum_{i = 1}^4 X^i \cA_i\) be a smooth function and vector field,  on \(\SIM(2)\).
Then, the norm is defined as \(\| X \| \coloneqq \sqrt{\cG(X, X)}\),
the gradient \(\nabla\) is defined by \(\cG(\nabla f, X) \coloneqq \diff f(X) \coloneqq X f\),
and the divergence is \(\divergence X = \tr(\nabla^\mathrm{LC}_\cdot X)\), with Levi-Civita covariant derivative \(\nabla^\mathrm{LC}\).
\begin{lemma}\label{lem:metric_tools}
The norm, gradient, and divergence can be expressed w.r.t.\ the left invariant frame respectively as
\begin{equation}\label{eq:metric_tools}
\| X \|^2 = \sum_{i = 1}^4 w_i^2 (X^i)^2, \ \ \nabla f = \sum_{i = 1}^4 w_i^{-2} \cA_i f \cA_i, \ \ \divergence X = \sum_{i = 1}^4 \cA_i X^i - 2 X^4.
\end{equation}
\end{lemma}
\begin{proof}
One has \(\| X \|^2 = \cG(X, X) = \sum_{i = 1}^4 w_i^2 (X^i)^2\).
Next, note that 
\(\nabla f \eqqcolon \sum_{j = 1}^4 (\nabla f)^j \cA_j\), so that
\(\cA_i f = \cG(\nabla f, \cA_i) = w_i^2 (\nabla f)^i\),
whence \((\nabla f)^i = w_i^{-2} \cA_i f\).
Finally, by \cite[Thm.~8]{Sherry2026DiffusionSpace}, it holds that
\(\divergence X = \sum_{i = 1}^4 (\cA_i - \sum_{j = 1}^4 c_{j i}^j) X^i\),
where \(c_{i j}^k\) are the structure constants given by \([\cA_i, \cA_j] = \sum_{k = 1}^4 c_{i j}^k \cA_k\). Direct computation yields \(\sum_{j = 1}^4 c_{j i}^j = -2 \delta_{4 i}\), as required. \qed
\end{proof}
The \(-2X^4\) in the \textrm{div} was overlooked in \cite{Sharma2015LeftGroup}.
The metric also defines the length of a continuous and piecewise differentiable curve \(\gamma \in \PC^1([0, 1], \SIM(2))\):
\begin{equation}\label{eq:curve_length}
L(\gamma) \coloneqq \int_0^1 \Vert \dot{\gamma}(t) \Vert \diff t = \int_0^1 \sqrt{\cG_{\gamma(t)}(\dot{\gamma}(t), \dot{\gamma}(t))} \diff t.
\end{equation}
Note that we may always choose to parametrise curves with constant speed.
Suppose \(\gamma \in \PC^1([0, 1], \SIM(2))\) is parametrised such that \(\dot{\gamma}(t) \eqqcolon \sum_{i = 1}^4 c^i(t) \cA_i|_{\gamma(t)}\) with \(\Vert \dot{\gamma}(t) \|\) constant.
Then it can be shown that 
\begin{equation}\label{eq:length_squared}
L(\gamma)^2 = \int_0^1 \cG_{\gamma(t)}(\dot{\gamma}(t), \dot{\gamma}(t)) \diff t = \int_0^1 \sum_{i = 1}^4 w_i^2 c^i(t)^2 \diff t.
\end{equation}
The distance between a pair of points \(g, h \in \SIM(2)\) is then defined as
\begin{equation}\label{eq:distance}
d(g, h) \coloneqq \min\{L(\gamma) \mid \gamma \in \PC^1([0, 1], \SIM(2)), \gamma(0) = g, \gamma(1) = h\}.
\end{equation}
A geodesic is a distance minimiser; we will use the symbol \(\Gamma\) for geodesics.

\subsubsection{Exponential \& logarithm.}
\begin{figure}[t]
\centering
\begin{subfigure}{0.6\linewidth}
\centering
\includegraphics[width=\linewidth]{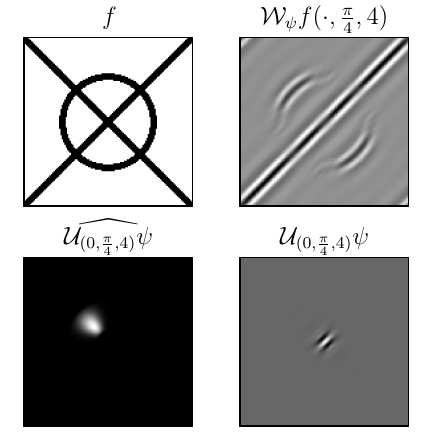}
\caption{Single scale (\(4\)) and orientation (\(\pi/4\)) from a wavelet transform using the Simoncelli pyramid.} 
\label{fig:wavelet_transform}
\end{subfigure}
\hfill
\begin{subfigure}{0.35\linewidth}
\begin{tikzpicture}
\node[anchor=south west,inner sep=0] (image) at (0,0) {\includegraphics[width=\linewidth]{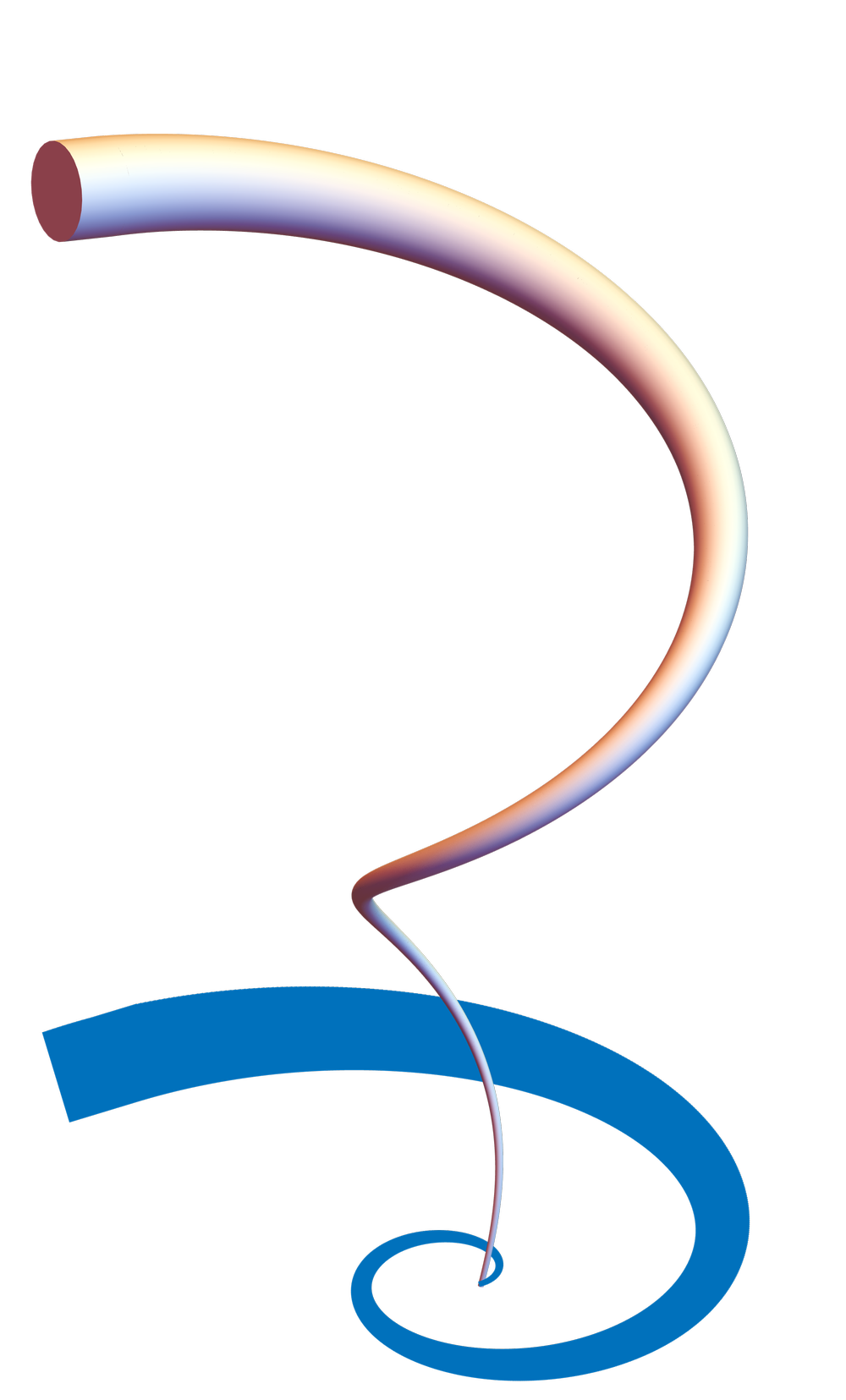}};
\begin{scope}[shift={($(image.south west)!0.5!(image.south east)$)},scale=0.4]
\draw[->,thick] (-3.2,0) -- ++(1.732,1) node[pos=1.15] {\(x\)};
\draw[->,thick] (-3.2,0) -- ++(-1.732,1) node[pos=1.15] {\(y\)};
\draw[->,thick] (-3.2,0) -- ++(0,2) node[pos=1.15] {\(\theta\)};
\end{scope}
\end{tikzpicture}
\caption{Exponential curve in \(\SIM(2)\) visualised in \(\R^2 \times S^1\) with tube thickness \(a\), and its spatial projection in blue.} 
\label{fig:spiral}
\end{subfigure}
\caption{On the left, an example of a wavelet transform using the Simoncelli pyramid. On the right, a \(\SIM(2)\) exponential curve and its spatial projection.}
\label{fig:overall_explainer}
\end{figure}

The Lie group exponential \(\exp: \sima(2) \to \SIM(2)\) is defined such that \(\{\exp(t X) \mid t \in \R\}\) is a one-parameter subgroup of \(\SIM(2)\) with \(\frac{\diff }{\diff t} \exp(t X)|_{t = 0} = X\) for all \(X \in \sima(2)\).
These one-parameter subgroups are called exponential curves, and coincide with the integral curves of left-invariant vector fields.
Exponential curves can be projected to \(\R^2\) by application to some reference element.
The resulting curves are self-similar `growth spirals', also called logarithmic spirals.
Fig.~\ref{fig:spiral} shows an exponential curve with its projection, where the thickness of the tube reflects the scale at that point in \(\SIM(2)\).

The exponential is surjective on \(\SIM(2)\), and so has an inverse \(\log: \SIM(2) \to \sima(2)\). 
Formulas for the \(\SIM(2)\) exponential and logarithm, in terms of elementary trigonometric functions, are well-known \cite[Eqs.~(65), (66)]{Sharma2015LeftGroup}. 

The logarithmic norm of \(g \in \SIM(2)\) is then the length of the exponential curve segment connecting \(g\) to the identity \(e\): for \(\gamma(t) \coloneqq \exp(t \log(g))\), 
\begin{equation}\label{eq:lognorm}
\rho(g) \coloneqq L(\gamma) = \int_0^1 \left\|\frac{\diff}{\diff t} \exp(t \log(g)) \right\| \diff t = \|\log(g)\|.
\end{equation}
As \(\gamma\) has constant speed we can apply \eqref{eq:length_squared}, setting \(\log(g) \eqqcolon \sum_{i = 1}^4 c^i \cA_i\), to see 
\begin{equation}\label{eq:lognorm_squared}
\rho(g)^2 = L(\gamma)^2 = \int_0^1 \sum_{i = 1}^4 w_i^2 c^i(t)^2 \diff t = \sum_{i = 1}^4 w_i^2 |c^i|^2.
\end{equation}

The metric \(\cG\) also induces the \emph{Riemannian} exponential \(\exp^\cG\) and logarithm \(\log^\cG\).
The Riemannian exponential \(\exp^\cG\) is defined by
\begin{equation}\label{eq:riemannian_exp}
\exp_g^\cG(X) = \Gamma(1)
\end{equation}
where \(\Gamma\) is the (constant speed parametrised) geodesic starting at \(\Gamma(0) = g \in \SIM(2)\) with initial velocity \(\dot{\Gamma}(0) = X \in T_g \SIM(2)\).
The Riemannian logarithm is defined by \(\log_g^\cG(\gamma(1)) = X\), so that \(\log_g^\cG \circ \exp_g^\cG = \operatorname{id}\).
Since the metric \(\cG\) is not bi-invariant \cite[Lem.~7.5]{Milnor1976Curvatures}, the Lie group and Riemannian exponentials do not coincide \cite[5-8(c)]{Lee2018RiemannianManifolds}.
However, as we will see in Thm.~\ref{thm:exponential_approximation}, the Lie group exponential closely approximates the Riemannian exponential (for practical settings of \(w_i\)).

\subsubsection{Group actions.}
Functions on \(\SIM(2)\) are naturally acted on by the group via the left regular representation \(\cL: \SIM(2) \mapsto B(\mathbb{L}_2(\SIM(2)))\), given by \(\cL_g U(h) \coloneqq U(g^{-1} h)\). Similarly, the group action of \(\SIM(2)\) on \(\R^2\) induces the left quasi-regular representation on \(\cU: \SIM(2) \to B(\mathbb{L}_2(\R^2))\) given by \(\cU_{(\vec{x}, R, a)} \psi(\vec{y}) \coloneqq \frac{1}{a} \psi((\vec{x}, R, a)^{-1} \vec{y})\), recall \eqref{eq:action}.
Both actions are irreducible and unitary. 

Operators are (\(\SIM(2)\)-)\emph{equivariant} if they commute with the group action on their domain and range.
Intuitively, equivariant operators respect the \(\SIM(2)\) translation, rotation, and scaling symmetries.
It is a well-known fact that the composition of equivariant operators is again equivariant. 
One can therefore achieve an equivariant processing pipeline by ensuring all components are individually equivariant.


\subsubsection{Continuous wavelet transform.}
We define the continuous wavelet transform (CWT) \(\cW_\psi f \in \mathbb{L}_2(\SIM(2))\) of a function \(f \in \mathbb{L}_2(\R^2)\) by \(\cW_\psi f(g) = (\cU_g\psi, f)_{\mathbb{L}_2(\R^2)}\),
where \(\psi \in \mathbb{L}_1(\R^2) \cap \mathbb{L}_2(\R^2)\) is called the mother wavelet. 
We scale the mother wavelet in its co-domain such that \(C_\psi = \frac{(\cW_\psi \psi, \cW_\psi \psi)_{\mathbb{L}_2(\SIM(2))}}{(\psi, \psi)_{\mathbb{L}_2(\R^2)}} = 1\). 
Then, by the general theorem of Grossmann, Morlet \& Paul \cite{Grossmann1985IntegralRepresentations}, one has the perfectly stable image reconstruction:
\begin{equation}\label{eq:cwt_reconstruction}
f(\vec{y}) = (\cW_\psi^* \cW_\psi f)(\vec{y}) = \int_{\SIM(2)} \cU_g \psi(\vec{y}) \; \cW_\psi f (g) \; \diff g.
\end{equation}
The processing pipeline is then as follows: we first lift the image \(f\) to a CWT \(\cW_\psi f\), we then process the CWT with some operator \(\Phi\) on \(\mathbb{L}_2(\SIM(2))\), and we finally reconstruct an image \(\cW_\psi^* \circ \Phi \circ \cW_\psi f\) using \eqref{eq:cwt_reconstruction}.

We use the commonly applied Simoncelli wavelet pyramid \cite{Simoncelli1995SteerableComputation},
with mother wavelet \(\hat{\psi}(\omega) \propto |\cos(\varphi)|^{N_o - 2} R(\rho)\),
where \(R(\rho) \coloneqq \cos\left(\frac{\pi}{2} \log_2(4 \rho)\right) \textbf{1}_{[1/8,1/2]}(\rho)\) and \(\omega = (\rho \cos(\varphi), \rho \sin(\varphi))\).
Fig.~\ref{fig:wavelet_transform} shows a single scale and orientation from a wavelet transform computed using the Simoncelli pyramid.

With this choice of wavelet, the CWT does not have the `fast reconstruction property', unlike e.g.\ the multi-scale cake wavelets \cite{Sharma2015LeftGroup} which are sub-optimal \(\SIM(2)\) extensions of optimal \(\SE(2)\)-cake-wavelets \cite{Sherry2025OrientationCake}.
We still, however, have exact image reconstruction via \eqref{eq:cwt_reconstruction}.
This means in particular that when processing the CWT with a time-dependent operator which starts at the identity, we depart from the original image.

One has \(\cW_\psi \circ \cU_g = \cL_g \circ \cW_\psi\), since \((\cW_\psi \cU_g f)(h) = (\cU_h \psi, \cU_g f) = (\cU_g^* \cU_h \psi, f)
= (\cU_{g^{-1} h} \psi, f) = (\cL_g \cW_\psi f)(h)\),
by unitarity of \(\cU\). By taking adjoints one has \(\cW_\psi^* \circ \cL_g = \cU_g \circ \cW_\psi^*\). Thus, to ensure equivariant image processing in the image domain
one must resort to left-invariant processing in the CWT domain, cf.~\cite[Thm.21]{PhDThesisRDuits}. 

The CWT and reconstruction are therefore equivariant operators, 
so that we can construct an image denoiser that commutes with translations, rotations, \emph{and} scalings by performing \(\SIM(2)\)-equivariant TV processing on CWTs.

\section{Total variation flow on \texorpdfstring{\(\SIM(2)\)}{SIM(2)}}\label{sec:tv-sim2}
In our proposed MS-RT-TV flow method, the CWT of an image is processed using TV flow on \(\SIM(2)\).
We here discuss the construction of \(\SIM(2)\) TV flow.
\begin{definition}[TV flow]\label{def:tv_flow}
Let \(U_0: \mathbb{L}_2(\Omega)\) for a compact \(\Omega \coloneqq D \times \SO(2) \times [a_\mathrm{min}, a_\mathrm{max}] \subset \SIM(2)\). Let \(\epsilon > 0\). Then the (\(\epsilon\)-)TV flow PDE is given by 
\begin{equation}\label{eq:TV_flow_PDE}
\begin{cases}
\partial_t W_\epsilon = \divergence\left(\frac{\nabla W_\epsilon}{\sqrt{\|\nabla W_\epsilon\|^2 + \epsilon^2}}\right), & \textrm{ on } \Omega \times \R_+, \\
\cG(\nabla W_\epsilon, n) = 0, & \textrm{ on } \partial \Omega \times \R_+, \\ 
W_\epsilon(\cdot, 0) = U_0, \, \textrm{ on } \Omega,
\end{cases}
\end{equation}
with \(n\) the outward facing normal on \(\partial \Omega\).
\end{definition} 

The Neumann boundary conditions \(\cG(\nabla W_\epsilon, n) = 0\) ensure that the total mass is preserved.
To see this, we note using Gauss' divergence theorem that 
\begin{equation*}
\partial_t \int \limits_\Omega W_\epsilon(g, t) \diff g  = \int \limits_\Omega \partial_t W_\epsilon(g, t) \diff g \overset{\eqref{eq:TV_flow_PDE}}{=} \int \limits_{\partial \Omega} \cG\left(\frac{\nabla W_\epsilon(\cdot, t)}{\sqrt{\|\nabla W_\epsilon(\cdot, t)\|^2 + \epsilon^2}}, n\right) \diff \sigma = 0,
\end{equation*}
with \(\diff \sigma\) the volume measure on \(\partial \Omega\) induced by the Haar measure.

Using techniques similar to those in \cite[Lem.~1]{Duits2019TotalOrientations,Smets2021TotalOrientations}, it can be shown that the solution \(W_\epsilon\) of the TV flow PDE~\eqref{eq:TV_flow_PDE} is indeed the \(\mathbb{L}_2\)-gradient flow of the \(\epsilon\)-regularised TV functional given by \(\TV_\epsilon(U) \coloneq \int_{\SIM(2)} \sqrt{\| \nabla U(g)\|^2 + \epsilon^2} - \epsilon \diff g\).
Moreover, \cite[Cor.~1]{Smets2021TotalOrientations} may be extended to show that \(W_\epsilon\) converges strongly in \(\mathbb{L}_2(\SIM(2))\) to the solution \(W_0\) of the gradient flow of the unregularised TV functional \(\TV(U) \coloneq \int_{\SIM(2)} \| \nabla U(g)\| \diff g\) as \(\epsilon \downarrow 0\).

We next show via a lemma that TV flow respects \(\SIM(2)\) symmetries.
\begin{lemma}[Invariant functionals induce equivariant flows]\label{lem:invariant_functionals_equivariant_flows}
Let \(G\) be a Lie group and let \(F: D \to (-\infty, +\infty]\) be a proper, lower semicontinuous, and convex functional on some dense domain \(D \subset \mathbb{L}_2(G)\). Let \(\Phi: [0, \infty) \times \mathbb{L}_2(G) \to \mathbb{L}_2(G)\) be the gradient flow evolution operator corresponding to \(F\).
Suppose \(F\) is invariant, i.e.\ \(F \circ \cL_g = F\) for all \(g \in G\), with \(\cL\) the left regular representation.
Then \(\Phi\) is equivariant, i.e.\ \(\Phi_t \circ \cL_g = \cL_g \circ \Phi_t\) for all \(t \in [0, \infty)\), \(g \in G\).
\end{lemma}
\begin{proof}
The evolution operator \(\Phi_t\) is well-defined for all time \cite[Thm.~4.0.4]{Ambrosio2005GradientFlows}.
Write \(\partial F (U) \coloneqq \{W \in \mathbb{L}_2(G) \mid F(V) - F(U) \geq (W, V - U)_{\mathbb{L}_2(G)} \forall V \in \mathbb{L}_2(G)\}\) for the sub-gradient of \(F\).
Then, 
\(\partial F (\cL_g U) = \cL_g \partial F (U) \coloneqq \{\cL_g W \mid W \in \partial F (U)\}\).
To see this, we note that \((\cL_g W, \cL_g (V - U))_{\mathbb{L}_2(G)} = (W, V - U)_{\mathbb{L}_2(G)}\), since \(\cL_g\) is a unitary operator for each \(g \in G\).
Now define \(U(t) \coloneqq \Phi_t U_0\) for some \(U_0 \in \mathbb{L}_2(G)\), and \(V(t) \coloneqq \cL_g U(t)\).
In particular, \(V(0) = \cL_g U(0)\), and \(-\partial_t V(t) = -\cL_g \partial_t U(t) \in \cL_g \partial F(V(t)) = \partial F(U(t))\).
Using the uniqueness of the flow \cite[Thm.~3.2]{Brezis1973OperateursMonotones}, \(V(t)\) is the solution with initial condition \(\cL_g U_0\). \qed
\end{proof}

\begin{theorem}[MS-RT-TV flow is equivariant]\label{thm:tv_flow_equivariance}
Define the MS-RT-TV flow operator by \(\Upsilon_t = \cW_\psi^* \circ \Phi_t^\epsilon \circ \cW_\psi: \mathbb{L}_2(\R^2) \to \mathbb{L}_2(\R^2)\), with \(\Phi_t^\epsilon\) the solution operator of \eqref{eq:TV_flow_PDE}. Then \(\Upsilon_t\) is equivariant.
\end{theorem}
\begin{proof}
Operator \(\Phi_t^\epsilon\) is the gradient flow evolution operator of the \(\epsilon\)-regularised TV functional \(\TV_\epsilon\), which is a proper, lower semicontinuous, and convex functional on \(\mathbb{L}_2(\SIM(2))\) \cite{Duits2019TotalOrientations,Smets2021TotalOrientations}. 
Evidently, \(\TV_\epsilon\) is invariant.
Hence, by Lem.~\ref{lem:invariant_functionals_equivariant_flows} on \(G = \SIM(2)\), operator \(\Phi_t^\epsilon\) is equivariant.
Since \(\Phi_t^\epsilon\) is a contraction \cite[Thm.~4.0.4]{Ambrosio2005GradientFlows}, \(\Upsilon_t\) is well-defined.
Since \(\cW\) and \(\cW^*\) are equivariant, it follows that the composition \(\Upsilon_t = \cW^* \circ \Phi_t^\epsilon \circ \cW\) is also equivariant. \qed
\end{proof}

\section{Approximation of geodesics by exponential curves}\label{sec:geodesics_approximated_by_exponential_curves}
We next provide a geometric intuition for how \(\SIM(2)\) TV flow exploits the group structure of the \emph{domain} of a CWT by allowing CWT coefficients to communicate with neighbours, in contrast to soft thresholding which acts in the \emph{co-domain}.

Take some element \((g_0, t_0) \in \SIM(2) \times \R_+\), such that locally \(\|\nabla W_\epsilon(g, t)\|\approx \|\nabla W_\epsilon(g_0, t_0)\|\). By left-invariance we can as well assume that \(g_0 = e\).
We then see via the divergence form in \eqref{eq:TV_flow_PDE}
that the TV flow diffuses locally around \((e, t_0)\).
By application of Varadhan's formula \cite{Varadhan1967BehaviourCoefficients} on the Riemannian manifold \((\SIM(2), \cG)\), this diffusion concentrates along geodesics departing from \(e\).

We now approximate these geodesics using exponential curves, an example of which is shown in Fig.~\ref{fig:spiral}. 
This approximation is common practice, and, as shown in Thm.~\ref{thm:exponential_approximation}, it is locally accurate under reasonable conditions on \(\cG\).

Specifically, for \(c \in \sima(2)\), we analyse the approximation of
the geodesic \(\Gamma(t) \coloneqq \exp^\cG_e(t c)\) \eqref{eq:riemannian_exp} by the exponential curve \(\gamma(t) \coloneqq \exp (t c)\),
and the Riemannian distance 
\(d(\exp(c), e)\) given by \eqref{eq:distance}, by the logarithmic norm given by \(\rho(\exp(c))\) given by \eqref{eq:lognorm}.
We will build on the Euler-Arnold equation for geodesics:
\begin{equation}\label{eq:euler_arnold}
\frac{d}{dt} \omega(t) = \ad^*_{\omega(t)} \omega(t),  
\end{equation}
with body velocity \(\omega(t) = (L_{\Gamma(t)})_*^{-1} \dot{\Gamma}(t)\),
and $\ad^*$ the $\cG$-adjoint of the adjoint:
\begin{equation}\label{eq:adjoint_of_adjoint}
\cG(\ad^*_X Y, Z) \coloneqq \cG(X, \ad_Y Z) \coloneqq \cG(X, [Y, Z]).
\end{equation}
The Euler-Arnold equation follows from \cite[Thm.~13.5.3]{MarsdenRatiu1999}, with Lagrangian \(l = \|\cdot\|^2\).
We now show that exponential curves closely approximate geodesics:
\begin{theorem}\label{thm:exponential_approximation}
Let \(\cG\) be the Riemannian metric given by \(\cG(\cA_i, \cA_j) = w_i^2 \delta_{ij}\) with respect to our left-invariant frame \eqref{eq:left-invariant_frame}, and let \(c \in \sima(2)\).
Then, 
\begin{equation}\label{eq:error_end_points}
(\, d(\exp_e^\cG(c), \exp(c))\,)^2 = \frac{1}{4}\Vert \ad^*_c c \Vert^2 + \mathcal{O}(\Vert c \Vert^6),
\end{equation}
where \(d\) is the Riemannian distance \eqref{eq:distance}, \(\exp_e^\cG\) is the Riemannian exponential \eqref{eq:riemannian_exp} at the identity, and \(\ad^*\) is the $\cG$-adjoint of the adjoint representation \eqref{eq:adjoint_of_adjoint}.
Define \(g \coloneqq \exp(c) \in \SIM(2)\). Then, $\rho(g)=\|c\|$ and we have the estimates
\begin{equation}\label{eq:error_distance}
\rho(g)^2 \geq d(g, e)^2 \geq \rho(g)^2 - \frac{1}{12} \Vert \ad^*_c c \Vert^2 + \mathcal{O}(\rho(g)^6),
\end{equation}
with $|c^{3}|<\pi$.
Here, \(\Vert \ad^*_c c \Vert^2\) can be expressed in components by
\begin{equation} \label{eq:ad_norm_components}
\begin{split}
\|\ad_c^*c\|^2
& = \frac{\big(w_1^2 c^1 c^4 + w_2^2 c^2 c^3\big)^2}{w_1^2}
 + \frac{\big(w_2^2 c^2 c^4 - w_1^2 c^1 c^3\big)^2}{w_2^2} \\
& + \frac{(w_1^2 - w_2^2)^2 (c^1 c^2)^2}{w_3^2}
 + \frac{\big(w_1^2 (c^1)^2 + w_2^2 (c^2)^2\big)^2}{w_4^2}.
\end{split}
\end{equation}
When \(w_2 \geq w_1\), \(\|\ad_c^*c\|^2\) can be estimated by
\begin{equation} \label{eq:ad_norm_estimate}
\|\ad^*_c c\|^2\;\leq\;\rho(g)^4
\begin{dcases}
\frac{1}{w_4^2} + \frac{(w_2^2 - w_1^2)^2}{4\,w_1^2 w_2^2 w_3^2}, \qquad \text{ if } w_4^2 \leq \frac{2 w_1^2 w_3^2}{w_2^2}, \\
\frac{w_1^2 w_2^2 w_3^2}{(w_1^2 + w_2^2)(3 w_2^2 - w_1^2)}\Big(\frac{1}{w_4^2} + \frac{w_2^2}{w_1^2 w_3^2}\Big)^2,  \text{ else.}
\end{dcases}
\end{equation}
\end{theorem}
\begin{proof} 
First we prove \eqref{eq:error_distance}, \eqref{eq:ad_norm_components}, \eqref{eq:ad_norm_estimate}, and afterwards we prove \eqref{eq:error_end_points}.

By left-invariance of the metric tensor field we can pull back the integrand of the action functional (5) to \(e\):
\begin{equation*}
d(g, e)^2 = \min_{\substack{\gamma(0) = e\\ \gamma(1) = g}} \int_0^1 \cG_{\gamma(t)}\big(\dot{\gamma}(t),\dot{\gamma}(t)\big) \diff t
= \min_{\substack{\gamma(0) = e\\ \gamma(1) = g}}\int_0^1 \cG_e\big(\omega(t),\omega(t)\big) \diff t.
\end{equation*}
with body velocity \(\omega(t)\) as in \eqref{eq:euler_arnold}.
For \(g =\exp(c)\) near \(e\), every curve \(\gamma\) from \(e\) to \(g\) that remains near to \(e\) can be written as
\(\gamma(t) = \exp(C(t))\), with \(C(t) = t c + \eta(t)\) for some \(\eta: [0, 1] \to \sima(2)\), \(\eta(0) = 0 = \eta(1)\).
Then \cite[Thm.~5.4]{Hall2015LieRepresentations}
\begin{equation} \label{eq:dexp}
\omega(t) = (L_{\gamma(t)}^{-1})_* \, \diff \exp_{C(t)}(\dot{C}(t)) = \frac{1 - \exp(-\ad_{C(t)})}{\ad_{C(t)}} \dot{C}(t).
\end{equation}
This turns the minimisation over curves in \(\SIM(2)\), yielding \(\gamma = \Gamma\),
into a minimisation over curves in \(\sima(2)\), yielding \(\eta= \eta_\mathrm{min}\).
We guard the $\exp$-bijection: \(|t c^3| \leq |c^3| < \pi\), $|C^3|<\pi$, and
insert \(C(t) = t c + \eta(t)\) and expand the integrand:
\begin{equation}\label{eq:hulp}
\int_0^1 \cG_e(\omega(t), \omega(t)) \diff t = \rho^2(g)
+ \int_0^1 \Big(\cG_e(\dot{\eta}, \dot{\eta})
- 2 t \cG_e\big(\ad_c^*c, \dot{\eta}\big)\Big) \diff t
+ \mathcal{O}(\rho(g)^5).
\end{equation}
where integration by parts gives \(-\int_0^1 2t \cG_e(\ad_c^*c, \dot{\eta}) \diff t =\int_0^1 2 \cG_e(\ad_c^*c, \eta) \diff t\), as $\eta(0)=\eta(1)=0$. Thereby the minimizer of the `correction' (i.e. the 2nd integral in  (\ref{eq:hulp})) is \(\eta_*(t) = \tfrac{1}{2} (t^2 - t) \ad_c^* c = \mathcal{O}(\rho(g)^2)\), with minimum value \(-\tfrac{1}{12} \|\ad_c^* c\|_\cG^2\). As the exact minimiser satisfies $\eta_{\min}=\mathcal O(\rho(g)^2)$  (\ref{eq:hulp}) applies to it.
As \(\rho^2 - d^2(\cdot, e)\) is even in \(c\) (by inversion invariance), the 5th order term vanishes.
Hence, \(\eta_\mathrm{min}\) produces the minimum value
\(-\tfrac{1}{12}\,\|\ad_c^* c\|_\cG^2 + \mathcal{O}(\rho(g)^6)\), and we get:
\begin{equation} \label{eq:drhoid}
d^2(g, e) = \rho^2(g) - \frac{1}{12} \big \|\ad_c^* c\big\|^2 + \mathcal{O}(\rho(g)^6).
\end{equation}
Expressed in components, $\ad^*_c c$ is given by 
\begin{equation*}
\textstyle \frac{w_1^2 c^1 c^4 + w_2^2 c^2 c^3}{w_1^2} A_1
+ \frac{w_2^2 c^2 c^4 - w_1^2 c^1 c^3}{w_2^2} A_2
+ \frac{(w_1^2 - w_2^2) c^1 c^2}{w_3^2} A_3
-\frac{w_1^2 |c^1|^2 + w_2^2 |c^2|^2}{w_4^2} A_4,
\end{equation*}
and \eqref{eq:ad_norm_components} follows by taking the norm.
Write $\|\ad_c^*c\|^2 = \|c\|^4 \left(\frac{\|\ad_c^*c\|^2}{\|c\|^4} \right)$.
Straightforward estimation 
(optimising over an elliptic and parabolic quadratic form for the first two and final two terms of \eqref{eq:ad_norm_components})
provides upper bound \eqref{eq:ad_norm_estimate}. 
The upper bound in \eqref{eq:error_distance} follows as \(t \mapsto  \exp(tc)\) is a non-optimal curve connecting \(e\) and \(g\). 

For \eqref{eq:error_end_points} we apply \eqref{eq:dexp} to 
$\exp(\Omega(t)) = \exp^\cG_e(tc)$, we invert 
and integrate \(\Omega(t) = \int_0^t x / (1\!-\!e^{-x}) \omega(\tau) \diff \tau\), \(x = \ad_{\Omega(\tau)}\).
Taylor expansion in \(x\), and Picard iterations up to 4th order give: 
\(\Omega(1) = \log\exp^\cG_e(c) = c + \tfrac{1}{2} a + \tfrac{1}{6} b + \tfrac{1}{12} [c, a] + \mathcal{O}(\rho^4(g))\), with \(a = \ad^*_c c\), \(b = \ad^*_a c + \ad^*_c a\). 
By left-invariance
\(d(\exp^\cG_e(c), \exp(c))^2 = d(e, \exp(Z))^2\) with
\(Z = \log(\exp(-c) \exp^{\cG}_e(c)) = \tfrac{1}{2} a + \tfrac{1}{6} (b - [c, a]) + \mathcal{O}(\rho^4(g))\), and as
\(\cG(a, b - [c, a]) = 0\), \(\|\ad^*_Z Z\|^2 = \mathcal{O}(\|c\|^6)\), \eqref{eq:drhoid} applied to \(g = \exp(Z)\) gives the required (\ref{eq:error_end_points}): $d(\exp^\cG_e(c), \exp(c))^2 = d(e, \exp(Z))^2 = (\tfrac{1}{4} \|a\|^2 + \mathcal{O}(\rho^6(g))$.
\qed
\end{proof}
Remarkably, the difference comes primarily from the (Levi-Civita) acceleration, which vanishes along geodesics but not along exponential curves. 
\begin{corollary} \label{cor:relative_error_acceleration}
For \(c \in \sima(2)\) and \(g = \exp(c)\), the relative error of the logarithmic norm to the distance depends on the Levi-Civita connection $\nabla^\mathrm{LC}$ via
\begin{equation}\label{eq:relative_error}
\frac{\rho^2(g) - d(g, e)^2}{\rho^2(g)} = \frac{\rho^2(g)}{12} \cE(c) + \mathcal{O}(\rho^4(g)),
\textrm{ with }
\cE(c) \coloneqq \frac{\|\nabla^\mathrm{LC}_\cC \cC\|^2}{\|c\|^4},
\end{equation}
with \(\cC\) the left-invariant vector field generated by \(c\): $\cC_g = (L_g)_*c$.
Hence, exponential curves differ from geodesics by their acceleration.
Riemannian curvature enters only indirectly;
e.g., when \(w_4^2 \leq \frac{2 w_1^2 w_3^2}{w_2^2}\), \(w_2 \geq w_1\), there is the sharp bound
\(\cE(c) \leq - \tfrac{1}{2} \big(S_{\SE(2)} + S_{\Aff^+(1)}\big)\),
with \(S_{\SE(2)} = -\frac{(w_2^2 - w_1^2)^2}{2 w_1^2 w_2^2 w_3^2}\) and \(S_{\Aff^+(1)} = -\frac{2}{w_4^2}\)
the scalar curvatures of the subgroups generated by \(\{A_1, A_2, A_3\}\) and \(\{A_1,A_4\}\).
\end{corollary}
\begin{proof}
Operator \(\ad\)  extends to left-invariant vector fields by push forward of left-multiplication \(\left.(\ad_\cA \cB) \right|_g \coloneqq (L_g)_*\ad_A B\), where \(A, B \in \sima(2)\) generate \(\cA, \cB\), respectively: \(\ad_\cA \cB = [\cA, \cB]\). 
Then by definition \(\cG(\ad^*_\cA \cA, \cB) = \cG(\cA, [\cA, \cB])\).
Using that \(\nabla^\mathrm{LC}\) is metric compatible and torsion-free, we find
\begin{equation*}
\cG(\cA, [\cA, \cB]) = \cG(\cA, \nabla^\mathrm{LC}_\cA \cB)-\cG(\cA, \nabla^\mathrm{LC}_\cB \cA) = \cG(\cA, \nabla^\mathrm{LC}_\cA \cB) - \tfrac{1}{2} \cB \cG(\cA, \cA).
\end{equation*}
Note that \(\cB \cG(\cA, \cA) = 0\) since \(\cG(\cA, \cA)\) is constant by left-invariance.
We again use metric compatibility to find \(\cG(\cA, \nabla^\mathrm{LC}_\cA \cB) = \cA \cG(\cA, \cB) - \cG(\nabla^\mathrm{LC}_\cA \cA, \cB)\),
with \(\cA \cG(\cA, \cB)\) also vanishing by left-invariance.
Since \(\cB\) was arbitrary, we conclude that \(\nabla^\mathrm{LC}_\cA \cA = -\ad^*_\cA \cA\) for any left-invariant vector field \(\cA\).

Let \(\gamma(t) \coloneqq \exp(t c)\) and \(\Gamma(t) \coloneqq \exp^\cG(t c)\) be an exponential curve and geodesic, respectively.
The derivative \(\dot{\gamma}\) extends smoothly to the left-invariant vector field \(\cC\) generated by \(c\), since \(\gamma\) is an integral curve of \(\cC\).
One then has that
\begin{equation} \label{eq:fund}
\nabla^\mathrm{LC}_{\dot\gamma} \dot{\gamma} = -\ad^*_\cC \cC, 
\textrm{ but } \nabla^\mathrm{LC}_{\dot{\Gamma}} \dot{\Gamma} = 0.
\end{equation}
The error term \(\cE\) in \eqref{eq:relative_error} follows by \eqref{eq:error_distance} from Thm.~\ref{thm:exponential_approximation}.
The upper bound in terms of scalar curvatures of \(\SE(2)\) and \(\Aff_+(1)\) follows by direct computation using standard formulas \cite{Milnor1976Curvatures} for these scalars.
The estimate is `sharp' as it holds with equality if \(c^4 = 0 = c^3\) and \(w_1 c^1 = w_2 c^2\). \qed
\end{proof}

\begin{remark}
The logarithmic norm is used e.g. in neurogeometrical neural networks (PDE-G-CNNs), which train equivariant PDE solvers.
Our error estimate \eqref{eq:error_distance} is far sharper than existing bounds (\cite[Lem.~5--7]{Bellaard2023AnalysisPDEGCNNs}, \cite[Lem.~5.7]{smets2022pde}).
\end{remark}

\begin{figure}
\centering
\begin{tabular}{ccc}
\includegraphics[width=0.25\linewidth]{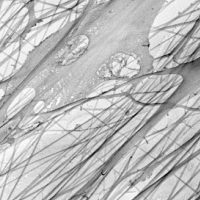} &
\includegraphics[width=0.25\linewidth]{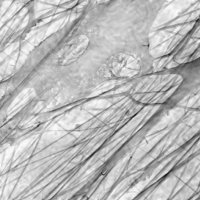}&
\includegraphics[width=0.25\linewidth]{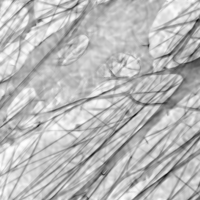} \\
(a) Clean image & (b) MS-RT-TV & (c) RT-TV \\
\includegraphics[width=0.25\linewidth]{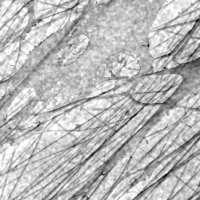} &
\includegraphics[width=0.25\linewidth]{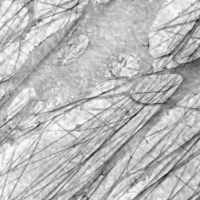} &
\includegraphics[width=0.25\linewidth]{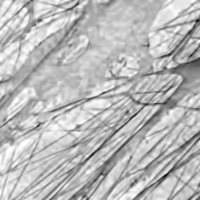} \\
(d) Noisy image & (e) CWT-Thresholding & (f) BM3D
\end{tabular}
\caption{Denoising of image \emph{collagen} degraded with correlated noise.}
\label{fig:collagen_qualitative}
\end{figure}

\section{Experiments}\label{sec:experiments}
\vspace{-0.2cm}
\pgfplotscreateplotcyclelist{mycycle}{%
  {BrickRed,solid,mark=none},
  {ForestGreen,solid,mark=none},
  {RoyalBlue,solid,mark=none},
  {RoyalPurple,solid,mark=none},
}

\pgfplotsset{
  myaxis/.style={
    width=\linewidth,
    height=4.5cm,
    xlabel={\(t / t_\mathrm{opt}\)},
    xmin=0, xmax=2,
    xtick={0,1,2},
    enlargelimits=false,
    no markers,
    line width=1.2pt,
  },
}

\begin{figure}[htbp]
\centering
\begin{subfigure}[t]{0.40\linewidth}
\centering
\begin{tikzpicture}
\begin{axis}[
  name=collagen,
  myaxis,
  width=\linewidth,
  ylabel={PSNR (dB)},
  ymin=24.5, ymax=27.5,
  ytick={24.5,25,25.5,26,26.5,27,27.5},
  cycle list name=mycycle,
]
\addplot[Gray,thin,forget plot] coordinates {(1,24) (1,28)};

\addplot table[x index=0, y index=1] {collagen_TV_SIM2.dat};
\addplot table[x index=0, y index=1] {collagen_TV_SE2.dat};
\addplot table[x index=0, y index=1] {collagen_threshold.dat};
\addplot table[x index=0, y index=1] {collagen_BM3D.dat};
\end{axis}
\end{tikzpicture}
\caption{\emph{collagen}}
\label{fig:collagen_quantitative}
\end{subfigure}
\hfill
\begin{subfigure}[t]{0.40\linewidth}
\centering
\begin{tikzpicture}[trim axis right]
\begin{axis}[
  name=monalisa,
  myaxis,
  width=\linewidth,
  ymin=25, ymax=30,
  ytick={25,26,27,28,29,30},
  cycle list name=mycycle,
  legend style={at={(1.03,1)}, anchor=north west, outer sep=0pt},
]
\addplot[Gray,thin,forget plot] coordinates {(1,25) (1,30)};

\addplot table[x index=0, y index=1] {monalisa_TV_SIM2.dat};
\addplot table[x index=0, y index=1] {monalisa_TV_SE2.dat};
\addplot table[x index=0, y index=1] {monalisa_threshold.dat};
\addplot table[x index=0, y index=1] {monalisa_BM3D.dat};

\legend{
  \scriptsize MS-RT-TV,
  \scriptsize RT-TV,
  \scriptsize Thresholding,
  \scriptsize BM3D
}
\end{axis}
\end{tikzpicture}
\caption{\emph{Mona Lisa}}
\label{fig:monalisa_quantitative}
\end{subfigure}%
\hspace{0.18\linewidth}
\caption{PSNRs of denoising methods over scale relative to optimal scale.}
\label{fig:quantitative}
\end{figure}
We test our proposed MS-RT-TV flow by denoising the \emph{collagen} image (see Fig.~\ref{fig:collagen_qualitative} (a)), which is a medical image of collagen fibres, and the \emph{Mona Lisa} (omitted for space).
The images are corrupted using correlated white noise, made by sampling white noise with intensity \(\sigma = 50\) which is then blurred with a Gaussian kernel with standard deviation \(\rho = 1\) (see Fig.~\ref{fig:collagen_qualitative} (b)).
We compare MS-RT-TV flow to:
(1) RT-TV flow, which performs \(\SE(2)\) TV flow on orientation scores \cite{Chambolle2019TotalVariation,Smets2021TotalOrientations}, to study the influence of scale decomposition;
(2) soft-thresholding of CWT coefficients \cite{Donoho1995DenoisingThresholding}, to assess the benefit of exploiting the geometry of the domain;
(3) BM3D \cite{Dabov2007ImageFiltering}, as a classical non-PDE baseline.
For Python implementations and parameters \(w_1, \ldots, w_4>0\), see
\ifcameraready
\url{https://github.com/LuisAlbertZM/multiscaleTVFlow}.
\else
\textbf{anonymous}.
\fi
There we tested the method on 10 various images. 
Quantitatively, we always observe the same behavior as in Fig.~\ref{fig:quantitative}. 
Qualitatively, we observed that the SIM(2) methods were more robust to different noise variations, whereas BM3D and TRV 
better preserved sharp step-edges.

We use forward Euler time discretisation, and compute derivatives with 
a \(\SIM(2)\) adaptation of the scheme in \cite{Chambolle2011AFP}.
Denoising a \(256 \times 256\) image takes \(\lesssim 1\) s for all methods (CPU: Intel Core i7-11800H; GPU: NVIDIA RTX A2000 Mobile).

Fig.~\ref{fig:quantitative} shows the peak signal-to-noise ratio (PSNR) for each method as a function of the scale parameter (e.g. evolution time) normalised to the scale parameter with the best performance. This allows us to not only assess the best possible performance, but also the stability of the method: one might not know the optimal scale.
The best PSNRs on \emph{collagen} are 
27.15, 26.51, 26.48, 25.60 dB
for MS-RT-TV, RT-TV, soft-thresholding, and BM3D, so MS-RT-TV improves PSNR by
\(2~\% - 6~\%\).
For \emph{Mona Lisa} we get PSNRs 29.60, 26.92, 29.14, 26.65 dB, so PSNR improves by \(2~\% - 11~\%\).
All methods have similar stability.
The optimally denoised collagen images are shown in Fig.~\ref{fig:collagen_qualitative}. 
Qualitative differences are small as the plateaus are similarly regularised, but multiple scale line crossings are preserved better and sharper with MS-RT-TV than RT-TV.

\subsubsection{Conclusion.}
We introduce MS-RT-TV flow as a multi-scale extension to RT-TV flow \cite{Chambolle2019TotalVariation,Smets2021TotalOrientations}.
We prove that it is \(\SIM(2)\)-equivariant (Thm.~\ref{thm:tv_flow_equivariance}).
In Thm.~\ref{thm:exponential_approximation} we prove approximation bounds of geodesics, along which the MS-RT-TV flows, by exponential curves. This result improves on existing bounds such as in \cite{Bellaard2023AnalysisPDEGCNNs}.
We compared the practical denoising capabilities of MS-RT-TV to RT-TV, soft-thresholding of wavelet coefficients \cite{Donoho1995DenoisingThresholding}, and BM3D \cite{Dabov2007ImageFiltering}, on a few test images corrupted by (correlated) noise: MS-RT-TV outperforms these baselines in terms of PSNR by \(2~\% - 6~\%\),
and qualitatively preserves multiple scale line crossings more sharply than RT-TV.

\ifcameraready
\subsubsection{\ackname}
{\small
The Dutch Research Council (NWO) is gratefully
acknowledged for financial support via VIC.202.031 (Duits, Geometric learning for Image Analysis \href{https://www.nwo.nl/en/projects/vic202031}{nwo.nl/en/projects/vic202031}).
The research is partly funded by the DELTAS project (24PPS053, TKI-HTSM/240170,  2024-2029) with TU/e and  ASML, within the PPS Innovation scheme (23SP014 - Semiconductor Manufacturing Equipment), where we gratefully acknowledge the High Holland Tech organization for financial support. 
We gratefully acknowledge the Eindhoven AI Institute (EAISI) for its financial support through the \href{https://www.tue.nl/en/research/institutes/eindhoven-artificial-intelligence-systems-institute/ai-research/eaisi-emdair-program/#c392690}{EMDAIR programme}.
}
\fi



\bibliographystyle{splncs04}
\bibliography{bibliography.bib}

\end{document}